%% file: main.tex
\documentclass[letterpaper]{article} 
\usepackage[preprint]{aaai2027}  
\usepackage[hyphens]{url}  
\usepackage{graphicx} 
\usepackage{natbib}  
\usepackage{caption} 
\usepackage{algorithm}
\usepackage{algorithmic}
\usepackage{subcaption}
\usepackage{amsmath,amssymb}

\usepackage{newfloat}
\usepackage{listings}
\DeclareCaptionStyle{ruled}{labelfont=normalfont,labelsep=colon,strut=off} 
\floatstyle{ruled}
\newfloat{listing}{tb}{lst}{}
\floatname{listing}{Listing}

\usepackage{booktabs}
\usepackage{amsmath}
\usepackage{amssymb}
\usepackage{amsfonts}

\usepackage{xspace}
\newcommand{\method}{\textsc{MICA}\xspace}

\title{\method: Multi-resolution Inference via Curvature-adaptive Scheduling and Entropy-aware Attention}
\author{
    Huimin Liu\textsuperscript{\rm 1,2},
    Weibo Zhao\textsuperscript{\rm 2},
    Lansong Diao\textsuperscript{\rm 2},
    Yuxue Liu\textsuperscript{\rm 2},
    Yicheng Ji\textsuperscript{\rm 2,3},
    Bujiao Chen\textsuperscript{\rm 2},
    Jiangsu Du\textsuperscript{\rm 1}\thanks{
        Corresponding authors.},
    Nong Xiao\textsuperscript{\rm 1},
    Wenchao Zhou\textsuperscript{\rm 2}\footnotemark[1]
}
\affiliations{
    \textsuperscript{\rm 1}Sun Yat-sen University\\
    \textsuperscript{\rm 2}Alibaba Group\\
    \textsuperscript{\rm 3}Zhejiang University
}

\begin{document}

\maketitle


\begin{abstract}

Diffusion Transformer (DiT) architectures have demonstrated strong performance in video generation. However,
the quadratic complexity of self-attention, coupled with iterative flow matching solvers, imposes prohibitive inference latency. 
Existing paradigms incur substantial computational redundancy: they perform static full-resolution processing across all layers and follow heuristic noise schedules, failing to exploit the highly non-uniform spatiotemporal information density of the generative ODE.
Temporally, trajectory curvature provides an indicator of local integration difficulty. Spatially, layer-wise attention entropy characterizes the concentration of token interactions. 
Motivated by these observations, we propose \method, a multi-resolution acceleration framework integrating Curvature-Adaptive Scheduling (CAS) and Entropy-Aware Sparse Linear Attention (EA-SLA). CAS uses curvature profiles to guide resolution-stage partitioning and integration-step allocation, while EA-SLA retains dense attention in selected high-entropy layers and applies sparse linear attention to the remaining layers. 
For 720p generation on a single NVIDIA H20 GPU, \method achieves speedups of up to $12.42\times$ on Wan2.1-14B and $7.53\times$ on LingBot-1.3B, while keeping VBench scores within 1.79 and 0.94 points of dense inference, respectively.
\end{abstract}


\input{tex/1-Introduction}
\input{tex/2-Related-Works}
\input{tex/3-Motivation}

\input{tex/4-Methods}
\input{tex/5-Experiments}
\input{tex/6-Conclusion}

\clearpage
\bibliography{aaai2027}

\clearpage
\appendix
\input{tex/Appendix}


\end{document}

%% file: tex/1-Introduction.tex
\section{Introduction}
Recent advancements in Diffusion Transformers (DiTs)~\cite{DiT,AllAreWorth,Sit} driven by the Flow Matching paradigm~\cite{lipman2023flow,RectifiedFlow,albergo2022building,song2020score} have become the de facto standard for complex visual synthesis tasks~\cite{lingbot,opensora,kling,kong2025hunyuanvideosystematicframeworklarge}, exemplified by state-of-the-art models like Wan~\cite{wan2025wan} and Movie Gen~\cite{MovieGen}. While this paradigm mathematically streamlines the generative process, it still incurs severe inference latency. For instance, synthesizing a five-second 720p video using the Wan 14B model takes approximately an hour and a half on a single H20 GPU.


To alleviate this computational burden, we revisit the
generative ODE from the perspective of information
accumulation. Rather than being uniformly distributed
throughout the generation process, the \textit{spatiotemporal
information density} varies considerably across denoising
steps and token interactions. Such non-uniformity can be
characterized from two complementary perspectives:
temporally, by the curvature of the generative trajectory,
which reflects the rate of change of the predicted vector
field; and spatially, by attention entropy, which
characterizes the concentration of token interactions.
These two indicators motivate distinct opportunities for
reducing inference computation.

\begin{figure*}[!t] 
\centering
\includegraphics[width=0.90\textwidth]{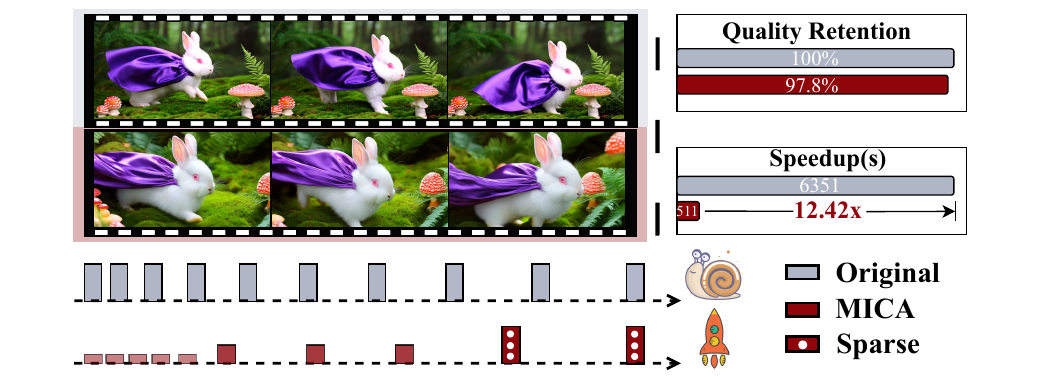} 
\caption{\textbf{Joint Spatio-Temporal Acceleration via \method.} Visual results on Wan (prompt: \textit{``A white rabbit in a forest.''}; see ~\ref{sec:prompts}). \method achieves a $12.42\times$ speedup with a 1.79-point decrease in aggregate VBench score at 720p.}
\label{fig:introduction}
\end{figure*} %




\noindent\textbf{Temporal dimension.}
The generative process exhibits a coarse-to-fine nature,
where global structures and low-frequency components
typically emerge during early denoising steps, while
high-frequency details are progressively refined in later
stages~\cite{si2023freeu,spectralprogressivediffusionefficient}.
This property has motivated progressive generation
approaches~\cite{PyramidalFlow,korzhenkov2026pyramidalwan,jenga}
that gradually increase spatial resolution along the
denoising trajectory, reducing computation on
noise-dominated high-frequency components.
However, determining when to increase resolution and how
to distribute integration steps across resolution stages
remains an important challenge.
Trajectory curvature provides a natural indicator for
guiding these scheduling decisions.

\noindent\textbf{Spatial dimension.}
Even within a single denoising step, the importance of
token interactions is non-uniformly distributed across
transformer layers. While some layers exhibit broadly
distributed attention patterns, others concentrate their
attention on a relatively small subset of tokens.
This heterogeneity provides opportunities for sparse
attention~\cite{zhang2025spargeattn,zhang2025vsafastervideodiffusion,zhang2025sla}
to reduce the computational cost of token interactions.
However, applying a uniform attention approximation across
all layers may overlook their varying attention
characteristics. Attention entropy provides a practical
indicator for differentiating these layers and guiding
selective attention approximation.

Motivated by these observations, we propose \method,
a multi-resolution inference framework that exploits
the non-uniform spatiotemporal information density
of the generative ODE.
Temporally, we introduce \textbf{Curvature-Adaptive
Scheduling (CAS)}, which leverages trajectory curvature
to guide resolution-stage partitioning and integration-step
allocation, shifting computation from expensive
high-resolution stages to low-resolution stages.
Spatially, we propose \textbf{Entropy-Aware Sparse
Linear Attention (EA-SLA)}, which retains dense attention
in high-entropy layers while applying sparse linear
attention to the remaining layers.
Together, these two techniques reduce both the number
of tokens processed throughout the denoising trajectory
and the cost of token interactions within
high-resolution steps.

In summary, our main contributions are as follows:

\begin{itemize}
    \item We propose \method, a hierarchical inference
    framework that integrates multi-resolution generation
    and selective sparse attention to exploit the
    non-uniform spatiotemporal information density
    of video generation.

    \item We introduce a curvature-adaptive scheduling
    strategy that leverages trajectory curvature to
    guide resolution-stage partitioning and
    integration-step allocation.

    \item We design an entropy-aware attention routing
    strategy that selectively applies sparse linear
    attention according to layer-wise attention entropy.

    \item Experiments on Wan2.1-14B and LingBot-1.3B
    demonstrate inference speedups of up to 12.42$\times$
    and 7.53$\times$, respectively, on a single NVIDIA
    H20 GPU, while largely preserving generation quality.
\end{itemize}

%% file: tex/2-Related-Works.tex
\section{Related Works}
\textbf{Video Diffusion Models.}
State-of-the-art video generation architectures increasingly adopt the Rectified Flow paradigm~\cite{RectifiedFlow}. By constructing a straight-line probability path between Gaussian noise and clean data, it simplifies synthesis into solving a continuous Ordinary Differential Equation (ODE). 
However, a severe computational bottleneck arises when solving this ODE in high-resolution video space with Diffusion Transformers (DiTs). Specifically, each numerical integration step computes dense self-attention~\cite{attention} over massive 3D spatiotemporal token sequences, repeating this process across dozens of solver steps.
This enormous computational burden---scaling quadratically with the 3D sequence length and linearly with the ODE steps---remains the primary barrier prohibiting their efficient deployment.

\textbf{Efficient Video Generation.}
To alleviate this latency, trajectory distillation~\cite{DMD,sCM} and architectural innovations~\cite{AdversarialDiffusion,luo2023latentconsistencymodelssynthesizing} enable few-step generation, often with additional training. A complementary line of research exploits inference-stage redundancies without retraining the base model.

Along the temporal dimension, feature caching~\cite{TeaCache} and feature
prediction~\cite{TaylorSeer} exploit inter-step feature
correlations to reduce redundant network evaluations.
Concurrently, multi-resolution frameworks
(\textit{e.g.}, Pyramidal-Flow~\cite{PyramidalFlow}) and
related progressive generation strategies~\cite{scaleWise,jenga,korzhenkov2026pyramidalwan,spectralprogressivediffusionefficient}
exploit the varying resolution requirements across
denoising stages by performing early generation
at lower resolutions.
However, the selection of resolution-transition
boundaries and noise schedules remains challenging,
particularly under aggressive step reduction.

Spatially, efforts focus on mitigating the $\mathcal{O}(N^2)$ complexity of 3D token attention. Sparse attention~\cite{zhang2025spargeattn,yuan2024ditfastattn,zhang2025vsafastervideodiffusion} and linear attention~\cite{zhou2026trainableloglinearsparseattention,wang2020linformer,gu2023mamba,yang2025gated} seek to prune or compress long-sequence token interactions, while hybrid operators such as Sparse-Linear Attention (SLA)~\cite{zhang2025sla} combine sparse softmax attention with a linear compensation branch. Recent studies further exploit heterogeneous attention patterns across layers and heads~\cite{chen2026sparse}, with attention entropy serving as a signal for adaptive sparsity allocation~\cite{wu2026usv,xu2026rigid}. In our framework, we leverage layer-wise attention entropy to selectively retain dense attention in high-entropy layers while applying SLA to the remaining layers during high-resolution refinement.

Building on these insights, we propose a unified
acceleration framework that integrates curvature-adaptive
scheduling and entropy-aware attention routing to
exploit spatiotemporal computational redundancies.

\begin{figure*}[!t]
    \centering
    \begin{subfigure}[b]{0.46\textwidth}
        \centering
        \includegraphics[width=\textwidth]{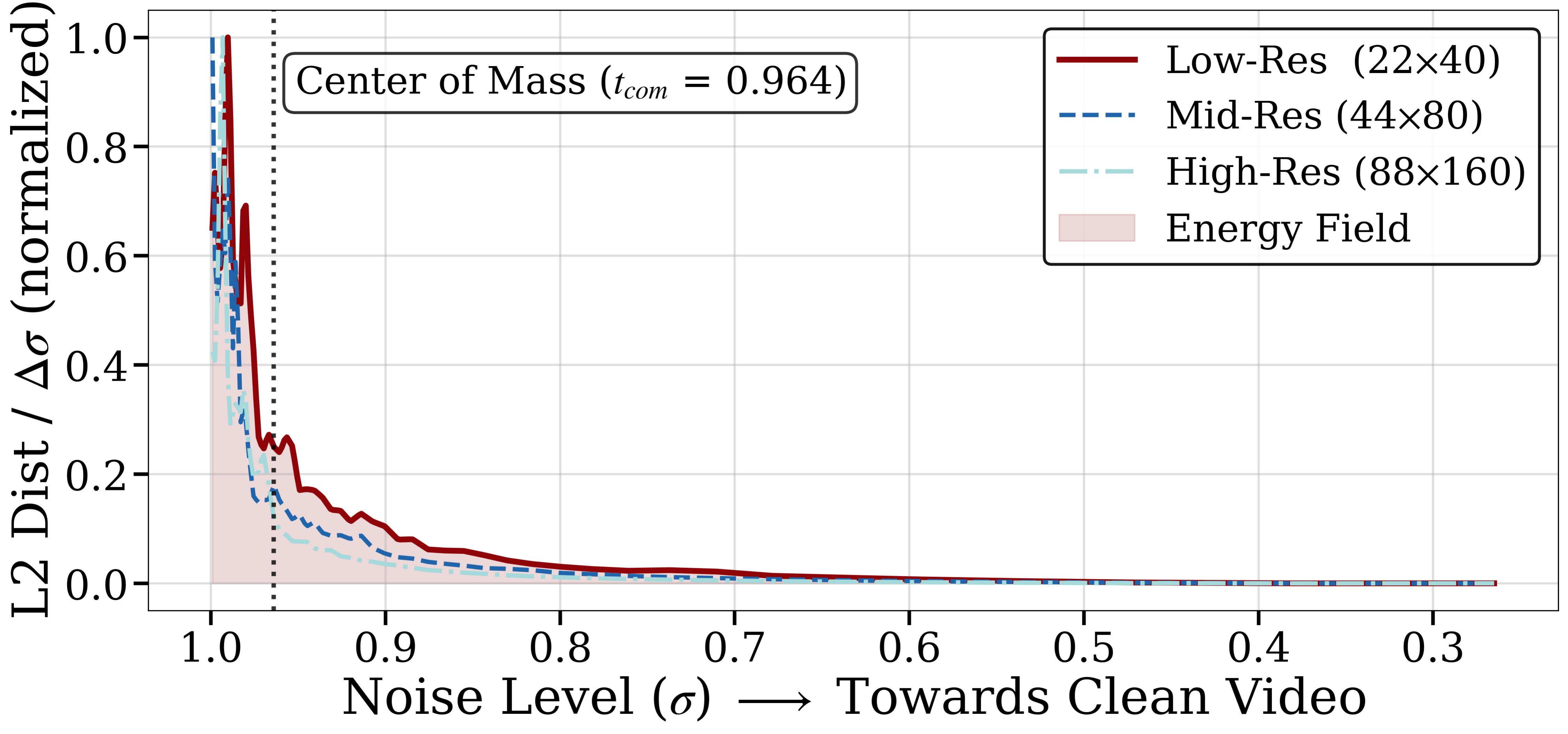} 
        \caption{Temporal Dynamics (Curvature)}
        \label{fig:motivation_curvature}
    \end{subfigure}
    \hfill 
    \begin{subfigure}[b]{0.46\textwidth}
        \centering
        \includegraphics[width=\textwidth]{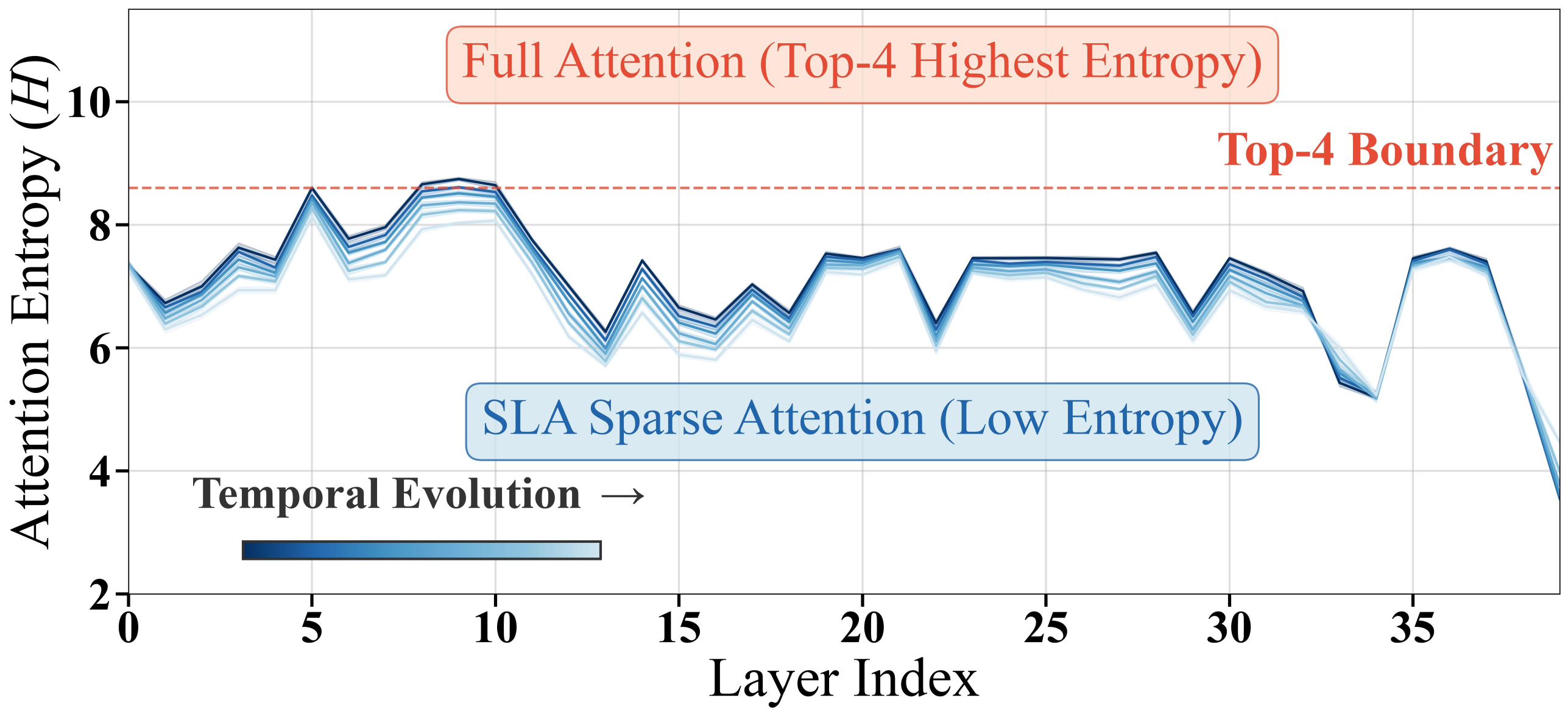} 
        \caption{Spatial Dynamics (Attention Entropy)}
        \label{fig:motivation_entropy}
    \end{subfigure}
    
    \caption{\textbf{Empirical trajectory curvature and layer-wise attention entropy.} \textbf{(a)} Normalized trajectory curvature across the evaluated resolutions, with its center of mass annotated. \textbf{(b)} Layer-wise attention entropy averaged across 30 prompts during high-resolution integration steps.}
    \label{fig:motivation}
\end{figure*}

%% file: tex/3-Motivation.tex
\section{Motivation}
\label{sec:prelim_and_motiv}



This section introduces the video generation trajectory (Sec.~\ref{sec:prelimaries}) and examines temporal curvature and layer-wise attention entropy as indicators for inference-time computation allocation (Sec.~\ref{sec:motivation}).

\subsection{Preliminaries}
\label{sec:prelimaries}

\textbf{Continuous Generative Trajectory.} 
Rectified Flow defines a straight interpolation between clean data and Gaussian noise. During inference, synthesis is formulated as solving the learned ODE $\frac{\mathrm{d}x_t}{\mathrm{d}t}=v_\theta(x_t,t)$. With a first-order Euler solver, the trajectory is discretized as:
\begin{equation}
x_{t_{i+1}} = x_{t_i} - (t_i - t_{i+1}) \cdot v_\theta(x_{t_i}, t_i), t_i>t_{i+1}
\label{eq:euler}
\end{equation}

\textbf{Dense Token Interactions.} 
At each inference step $t_i$, the network processes massive 3D token sequences derived from flattened spatiotemporal patches. The core computation is dominated by the global self-attention mechanism: $O = \text{Softmax}(QK^T / \sqrt{d})V$, which strictly enforces a computational complexity $\mathcal{O}(N^2)$ across all transformer layers.

\begin{figure*}[!t]
    \centering
    \includegraphics[width=0.88\textwidth]{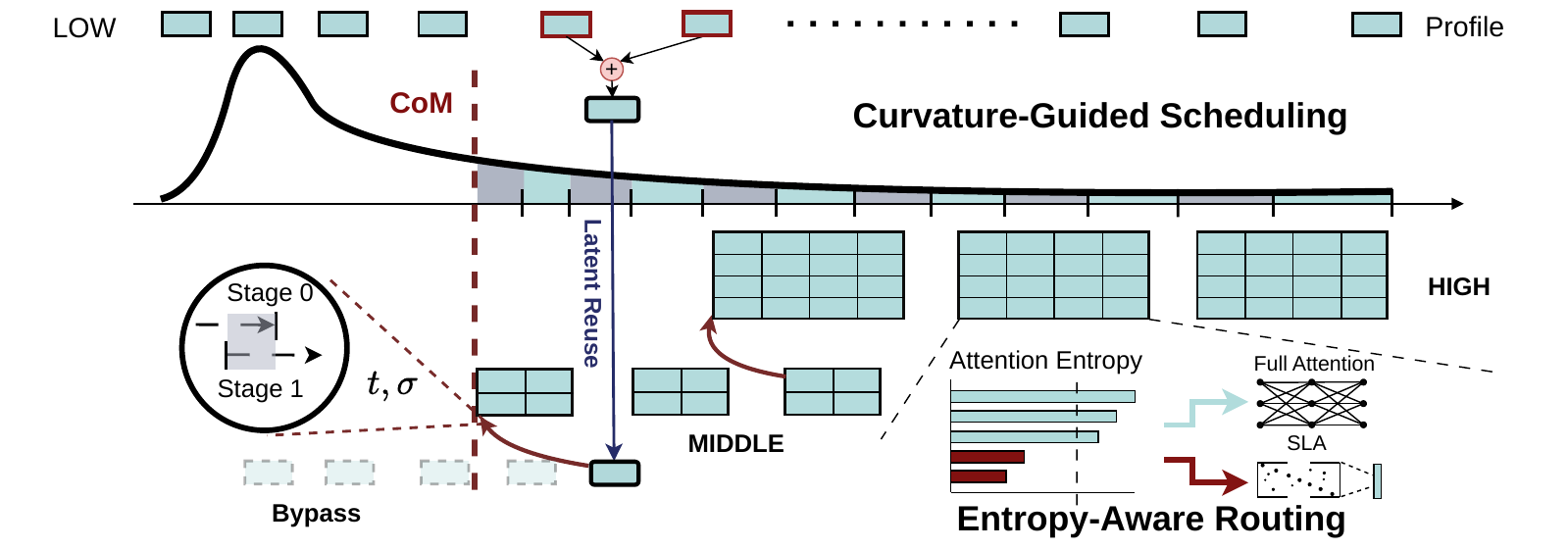} 
    
    \caption{\textbf{Overview of \method:} Joint spatiotemporal acceleration via curvature-adaptive scheduling and entropy-aware routing.}
    \label{fig:main_design}
\end{figure*}

\subsection{Observation: temporal and spatial information density}
\label{sec:motivation}

The generative ODE can exhibit non-uniform trajectory dynamics. We investigate this non-uniformity from two complementary perspectives: temporal and spatial dynamics.

\textbf{Temporal Dynamics: Trajectory Curvature.}
In numerical ODE solving, the Local Truncation Error (LTE) of an Euler step is mathematically dominated by the trajectory's second derivative (curvature, $\kappa(t) = \|\mathbf{x}''(t)\|$):
\begin{equation}
    \text{LTE} = \| \mathbf{x}(t - \Delta t) - \hat{\mathbf{x}}(t - \Delta t) \| \approx \frac{1}{2} \| \mathbf{x}''(t) \| \Delta t^2.
\end{equation}
Complementarily, under Rectified Flow, the one-step clean prediction $\hat{\mathbf{x}}_0(t) = \mathbf{x}(t) - t\,\mathbf{x}'(t)$ evolves at the rate $\|\frac{\mathrm{d}\hat{\mathbf{x}}_0(t)}{\mathrm{d}t}\| = t\|\mathbf{x}''(t)\|$, which directly reflects how rapidly the underlying video content changes along the trajectory.

By empirically analyzing the trajectory curvature $\|\mathbf{x}''(t)\|$ across resolutions (Figure~\ref{fig:motivation}a), we observe two consistent patterns. 
First, curvature concentrates sharply in the initial high-noise phase (\textit{e.g.}, $\sigma \in [0.95, 1.0]$), reflecting rapid shifts in the predicted vector field as the model resolves early directional uncertainty. Note that since $t = \sigma \approx 1$ in this high-noise regime, the clean-prediction drift $t\|\mathbf{x}''(t)\|$ closely tracks $\|\mathbf{x}''(t)\|$, exhibiting the same sharp early concentration before decaying rapidly. 
Second, the normalized curvature profiles align closely across spatial resolutions, suggesting that this early-stage non-linearity is predominantly governed by temporal noise dynamics rather than spatial resolution. 

These observations motivate a curvature-guided heuristic for temporal scheduling. 
Specifically, navigating the steep initial curvature $\|\mathbf{x}''(t)\|$ requires concentrating dense, fine-grained integration steps within this narrow high-noise regime to limit local truncation error---an operation that can be performed cheaply at low resolution while only coarse layouts are forming. 
At the same time, because denoising trajectories across resolutions exhibit inherent cross-resolution inconsistency~\cite{chen2026cross}, extending low-resolution processing too far into lower-noise regimes risks accumulating structural discrepancies that are difficult to rectify later. 
Consequently, the decay of the clean-prediction drift $t\|\mathbf{x}''(t)\|$ serves as a principled signal that the macro-structural layout has largely stabilized, prompting an early transition in noise space ($\sigma$) to higher resolutions and wider integration steps for fine-detail refinement.

\textbf{Spatial Dynamics: Frequency and Entropy.} 
Spatially, computational demand evolves in the opposite direction. During the highly curved initial phase, the ODE primarily constructs low-frequency global layouts, rendering high-resolution spatial processing largely redundant in this high-noise regime and allowing us to execute the dense initial steps efficiently at a reduced resolution.

Conversely, as the trajectory stabilizes in later stages, fine details emerge and necessitate high-resolution processing. Yet even within these high-resolution steps, token-interaction patterns are not uniformly distributed across transformer depth. From an information-theoretic perspective, Attention Entropy ($H = -\sum p \log p$) naturally captures this layer-wise heterogeneity: high-entropy layers exhibit broadly dispersed attention patterns that are more sensitive to sparsification, whereas low-entropy layers concentrate their attention weight on a small subset of tokens and are thus more amenable to sparse approximation. As depicted in Figure~\ref{fig:motivation}b, while attention entropy varies substantially across layers, its layer-wise ranking and profile remain highly consistent across the high-resolution integration steps. This temporal consistency makes it practical to identify high-entropy layers via lightweight one-shot profiling, retaining dense attention where interactions are dispersed while aggressively sparsifying the remaining layers.

Ultimately, rather than relying on static, uniform compute allocations, these empirical observations motivate an adaptive inference paradigm that aligns temporal step scheduling and spatial attention routing with trajectory curvature and layer-wise attention entropy.

%% file: tex/4-Methods.tex
\section{Method}
\label{sec:stream_framework}
We introduce \method, a unified training-free acceleration framework. To overcome the inherent conditioning drift in multi-resolution inference, we first enforce temporal-noise synchronization (Sec. \ref{sec:trajectory_sync}). Then, we leverage the intrinsic indicators established in Sec. \ref{sec:prelim_and_motiv} to synergize curvature-adaptive temporal scheduling (Sec.\ref{sec:temporal_scheduling} ) and entropy-aware spatial routing (Sec. \ref{sec:spatial_routing}).

\subsection{Multi-Resolution Trajectory and Synchronization}
\label{sec:trajectory_sync}
Early generative stages primarily process low-frequency macroscopic structures, making multi-resolution inference highly efficient. When transitioning to higher resolutions, existing training-free approaches often extrapolate to predict the clean data $x_0$, which inevitably deviates from the exact ODE trajectory at high noise levels.  We adopt variance-compensated upsampling \cite{PyramidalFlow}. Rather than heuristic extrapolation, this operator directly interpolates noisy latent $x_t$ and restores its marginal distribution by injecting calibrated corrective noise. Crucially, this compensation mathematically causes the physical noise level to backtrack at the resolution boundary: $\sigma_{start} = \frac{2\sigma_{end}}{1+\sigma_{end}}$, where $\sigma_{end}$ and $\sigma_{start}$ denote the noise levels at the end of the prior stage and the start of the subsequent stage, respectively.

In a strictly training-free context, the pre-trained network inherently expects the temporal condition $t$ to perfectly match the physical noise $\sigma$ of the input latent. Therefore, we explicitly enforce \textbf{Temporal-Noise Synchronization}. Rather than maintaining a monotonically decreasing $t$, we maintain consistency: $t = \sigma$ at every sampling step. By allowing the temporal condition $t$ to backtrack synchronously with the physical noise $\sigma_{start}$, this conceptually simple mechanism ensures the network is queried at its corresponding noise level, mitigating conditioning mismatch and enabling training-free multi-resolution inference.

\subsection{Curvature-Adaptive Temporal Scheduling}
\label{sec:temporal_scheduling}
With the trajectory synchronized, the next challenge is effectively allocating the limited step budget. Since ODE integration difficulty fluctuates significantly along the trajectory, relying on uniform step splits across resolution stages or static shift-based noise schedules is inefficient. We therefore propose a curvature-adaptive strategy that extracts a single low-resolution curvature profile $\kappa_{\text{low}}(\sigma) = \|\mathrm{d}v/\mathrm{d}\sigma\|$ and uses it to guide compute allocation at two hierarchical levels: macro-level stage partitioning and micro-level step allocation.

\textbf{Curvature-Adaptive Stage Partition and Latent Reuse.} 
As shown in Section~\ref{sec:motivation}, the initial high-noise phase exhibits steep temporal curvature, where dense integration steps are needed to control local truncation errors~\cite{EDM,DPM-solver}. Moreover, because high-frequency spatial details are heavily obscured by noise at large $\sigma$~\cite{ruderman1997origins}, early-stage generation is dominated by low-frequency macroscopic structures that can be modeled cheaply at low resolution. Combining these two insights, we allocate the majority of discrete steps (\textit{e.g.}, $N_{\text{low}}=39$ out of $50$) to the low-resolution stage to navigate the high-curvature regime without redundant spatial computation.

Next, we determine the noise boundary ($\sigma$) for transitioning to the mid-resolution stage. Because cross-resolution inconsistency~\cite{chen2026cross} discourages lingering at low resolution once coarse layouts stabilize, we weight the profiled curvature by $\sigma$ to obtain the clean-prediction drift profile $w_{\text{low}}(\sigma) = \sigma\,\kappa_{\text{low}}(\sigma) = \|\mathrm{d}\hat{\mathbf{x}}_0/\mathrm{d}\sigma\|$ at negligible cost, and compute its Center of Mass (CoM):
\begin{equation}
    \sigma_{\text{com}} = \frac{\sum w_{\text{low}}(\sigma_i) \cdot \sigma_i}{\sum w_{\text{low}}(\sigma_i)}.
\end{equation}
The CoM summarizes where structural evolution concentrates along the noise schedule, serving as a practical heuristic boundary for transitioning to mid-resolution once macroscopic layouts have largely emerged.

Due to the noise-level backward shift upon variance-compensated upsampling, inverting the transition relation from Section~\ref{sec:trajectory_sync} sets the low-resolution exit boundary to $\sigma_{\text{end}} = \frac{\sigma_{\text{com}}}{2 - \sigma_{\text{com}}}$ so that mid-resolution integration begins at $\sigma_{\text{com}}$. Denoting the remaining step fraction as $u_{b} = (N_{\text{total}} - N_{\text{low}}) / N_{\text{total}}$, the corresponding global shift parameter $s_{\text{global}}$ is analytically given by:
\begin{equation}
    s_{\text{global}} = \frac{\sigma_{\text{end}} \cdot (1 - u_{b})}{u_{b} \cdot (1 - \sigma_{\text{end}})}.
\end{equation}

\textbf{Equal-Curvature Noise Scheduling.} 
For the sparse steps within subsequent higher-resolution stages, we directly integrate the pure curvature profile $\kappa(\sigma)$ to maintain uniform velocity variation ($\Delta v$) across steps. Let $K = \int_{\sigma_{\text{end}}}^{\sigma_{\text{start}}} \kappa(x)\,\mathrm{d}x$ denote the total curvature mass over the stage ($\sigma_{\text{start}} > \sigma_{\text{end}}$). We construct the local Cumulative Distribution Function (CDF) as $C(\sigma) = \frac{1}{K} \int_{\sigma}^{\sigma_{\text{start}}} \kappa(x)\,\mathrm{d}x$. Partitioning this CDF into $N$ uniform segments and applying the inverse mapping $C^{-1}$ projects these equal-area bins back onto the noise schedule:
\begin{equation}
    \sigma_i = C^{-1}\!\left( \frac{i}{N} \right), \quad i = 0, 1, \dots, N.
\end{equation}
This construction enforces an equal curvature budget per step (\textit{i.e.}, $\int_{\sigma_{i+1}}^{\sigma_{i}} \kappa(x)\,\mathrm{d}x = \frac{K}{N}$). Consequently, with step size $\Delta\sigma_i = |\sigma_i - \sigma_{i+1}|$, the local Euler truncation error $\mathcal{E}_i$ along a smooth fixed-resolution trajectory satisfies:
\begin{equation}
\begin{split}
    \mathcal{E}_i &= \left\| \int_{\sigma_i}^{\sigma_{i+1}} \bigl(v(\tau) - v(\sigma_i)\bigr)\,\mathrm{d}\tau \right\| \\
    &\le \Delta\sigma_i \int_{\sigma_{i+1}}^{\sigma_{i}} \kappa(x)\,\mathrm{d}x = \Delta\sigma_i \left(\frac{K}{N}\right).
\end{split}
\end{equation}
Since $\Delta\sigma_i \le 1$, each step's local truncation error is uniformly upper-bounded by $\Delta\sigma_i (K/N) \le K/N$, while $\Delta\sigma_i$ naturally adapts to local trajectory geometry (Figure~\ref{fig:main_design})---assigning finer steps to steeper regions and wider steps to flatter ones. In practice, this schedule relies on the estimated low-resolution profile as an effective proxy rather than an exact fixed-resolution curvature.

\subsection{Entropy-Aware Spatial Routing}
\label{sec:spatial_routing}

While our temporal scheduling substantially reduces early-stage computation, late-stage high-resolution steps remain bottlenecked by the quadratic cost of dense self-attention. To alleviate this, we incorporate Sparse-Linear Attention (SLA)~\cite{zhang2025sla} as an efficient attention operator. For each head, let $Q, K, V \in \mathbb{R}^{N \times d}$, where $N$ is the token count and $d$ is the head dimension:
\begin{equation}
    O = \operatorname{SLA}(Q, K, V) = O^{\mathrm{sp}} + \operatorname{Proj}(O^{\mathrm{lin}}).
\end{equation}
SLA predicts block-level attention importance from pooled query--key scores to partition key--value blocks for each query block. The sparse branch $O^{\mathrm{sp}}$ computes normalized softmax attention over the selected critical blocks, while $O^{\mathrm{lin}}$ applies normalized linear attention to the remaining marginal blocks using the channel-wise feature map $\phi(x) = \operatorname{Softmax}_{d}(x)$. Here, $\operatorname{Proj} \in \mathbb{R}^{d \times d}$ is a learnable linear projection that aligns the linear branch with the sparse softmax branch. We follow SLA's blockwise implementation, which avoids materializing the full token-level attention matrix.

We reuse pre-aligned SLA weights without additional fine-tuning. Our layer-routing policy is orthogonal to the specific sparse attention operator, with SLA serving as the instantiation used in our experiments.

However, applying SLA uniformly across all layers overlooks their differing sensitivity to attention approximation. As shown in Figure~\ref{fig:motivation}b, attention entropy is highly heterogeneous across transformer depth, motivating layer-wise adaptive routing. At the first step of the high-resolution stage, we estimate the mean attention entropy of each layer $\ell$ using $N_q$ randomly sampled queries:
\begin{equation}
    H^\ell = -\frac{1}{N_q} \sum_{m=1}^{N_q} \sum_{j=1}^{N} p^\ell_{m,j} \log p^\ell_{m,j},
\end{equation}
where $p^\ell_{m,j}$ is the attention probability from sampled query $m$ to key $j$ in layer $\ell$. We set $N_q = 2048$ queries, each attending to all $N$ keys, which avoids the full $\mathcal{O}(N^2)$ profiling overhead while empirically keeping the entropy estimation error below $1\%$.

Because the layer-wise entropy profile remains highly consistent across high-resolution steps (Figure~\ref{fig:motivation}b), $H^\ell$ is computed only once. Since higher attention entropy indicates more dispersed token interactions that are more sensitive to sparse truncation~\cite{wu2026usv,xu2026rigid}, we route spatial computations by retaining exact full attention for the top-$k$ highest-entropy layers (\textit{e.g.}, $k = 4$) and applying SLA to the rest:
\begin{equation}
    \operatorname{Attn}^\ell = 
    \begin{cases} 
        \operatorname{FullAttn}(Q, K, V), & \text{if } \ell \in \mathcal{I}_{\text{top-}k}, \\
        \operatorname{SLA}(Q, K, V), & \text{otherwise},
    \end{cases}
\end{equation}
where $\mathcal{I}_{\text{top-}k}$ denotes the index set of the $k$ layers with the highest $H^\ell$. By concentrating dense quadratic computation on these high-entropy layers and delegating the remaining lower-entropy layers to SLA, \method effectively reduces high-resolution attention cost while preserving fine-grained structural integrity.

%% file: tex/5-Experiments.tex
\begin{table*}[!t]
\centering
\caption{\textbf{Main Results: Generation Quality and Inference Speedup.}}
\label{tab:main_results}
\resizebox{0.93\linewidth}{!}{
\begin{tabular}{ll cc ccc}
\toprule
\textbf{Base Model} & \textbf{Method} & \textbf{Latency (s)} $\downarrow$ & \textbf{Speedup} $\uparrow$ & \multicolumn{3}{c}{\textbf{VBench}} \\
\cmidrule(lr){5-7}
& & & & \textbf{Total Score} $\uparrow$ & \textbf{Quality} $\uparrow$ & \textbf{Semantic} $\uparrow$ \\
\midrule
Wan2.1 14B (480p) & Original (Dense) & 1451.76 & 1.00$\times$ & \textbf{83.17} & \textbf{84.15} & \textbf{79.26} \\
& Pyramidal Flow$^*$ & 238.69 & 6.08$\times$ & 75.88 & 79.58 & 61.06 \\
& \textbf{\method (Ours)} & \textbf{176.66} & \textbf{8.22$\times$} & \underline{80.44} & \underline{82.65} & \underline{71.63} \\
\midrule
Wan2.1 14B (720p) & Original (Dense) & 6351.42 & 1.00$\times$ & \textbf{83.55} & \textbf{84.44} & \textbf{79.99} \\
& Pyramidal Flow$^*$ & 928.51 & 6.84$\times$ & 77.12 & 79.80 & 66.43 \\
& \textbf{\method (Ours)} & \textbf{511.31} & \textbf{12.42$\times$} & \underline{81.76} & \underline{83.09} & \underline{76.47} \\
\midrule
LingBot 1.3B (480p)& Original (Dense) & 581.12 & 1.00$\times$ & \textbf{82.97} & \textbf{84.76} & \textbf{75.81} \\
& Pyramidal Flow$^*$ & 133.82 & 4.34$\times$ & 80.46 & 82.89 & 70.74 \\
& \textbf{\method (Ours)} & \textbf{105.76} & \textbf{5.49$\times$} & \underline{81.32} & \underline{83.65} & \underline{71.99} \\
\midrule
LingBot 1.3B (720p)& Original (Dense) & 2868.37 & 1.00$\times$ & \textbf{82.66} & \textbf{84.10} & \textbf{76.87} \\
& Pyramidal Flow$^*$ & 614.18 & 4.67$\times$ & 80.85 & 82.60 & 73.87 \\
& \textbf{\method (Ours)} & \textbf{380.89} & \textbf{7.53$\times$} & \underline{81.72} & \underline{83.37} & \underline{75.14} \\
\bottomrule
\end{tabular}
}
\end{table*}

\section{Experiments}
\label{sec:experiments}

\subsection{Experimental Setup}
Speed evaluations are conducted on a single NVIDIA H20 GPU (96GB VRAM) using PyTorch with \texttt{bfloat16} precision. We validate our training-free acceleration framework on state-of-the-art video models, specifically the text-to-video model Wan2.1-14B and the recent world model LingBot-1.3B~\cite{lingbot} at both 480p and 720p resolutions. For quality evaluation, we employ VBench~\cite{huang2024vbench} on NVIDIA H20 GPUs.



\subsection{Main Results}
\label{sec:main_results}

We compare \method against the original dense, full-resolution inference pipeline and a reproduced Pyramidal Flow baseline, denoted as Pyramidal Flow$^*$. To control for sampling budgets, Pyramidal Flow$^*$ uses the same stage-wise step allocations as \method (39/5/6 for Wan and 44/6 for LingBot) while retaining the official static shift parameters of 12 and 3, respectively. Across all evaluated multi-resolution variants, we enforce temporal--noise synchronization so that the latent noise level after each resolution transition matches the timestep supplied to the denoiser, as misalignment severely degrades generation quality. For \method, we retain full attention in the top-$k$ highest-entropy layers (Section~\ref{sec:spatial_routing}) and empirically set the critical-block ratio in Sparse-Linear Attention (SLA) to $0.1$ ($90\%$ sparsity) for the remaining layers.

As shown in Table~\ref{tab:main_results}, \method consistently achieves a stronger speed--quality trade-off than Pyramidal Flow$^*$ across both models and resolutions. On Wan2.1-14B, \method delivers $8.22\times$ (480p) and $12.42\times$ (720p) speedups, keeping the 720p VBench Total Score within 1.79 points of dense inference while outperforming Pyramidal Flow$^*$ by 4.64 Total Score points (and 10.04 Semantic points) at an additional $1.82\times$ speedup. On LingBot-1.3B, it reaches $5.49\times$ (480p) and $7.53\times$ (720p) speedups while remaining within 0.94 points of dense inference at 720p, demonstrating applicability across distinct video architectures.

\subsection{Ablation Study}
\label{sec:ablation_study}

\begin{figure}[!t]
    \centering
    \includegraphics[width=\columnwidth]{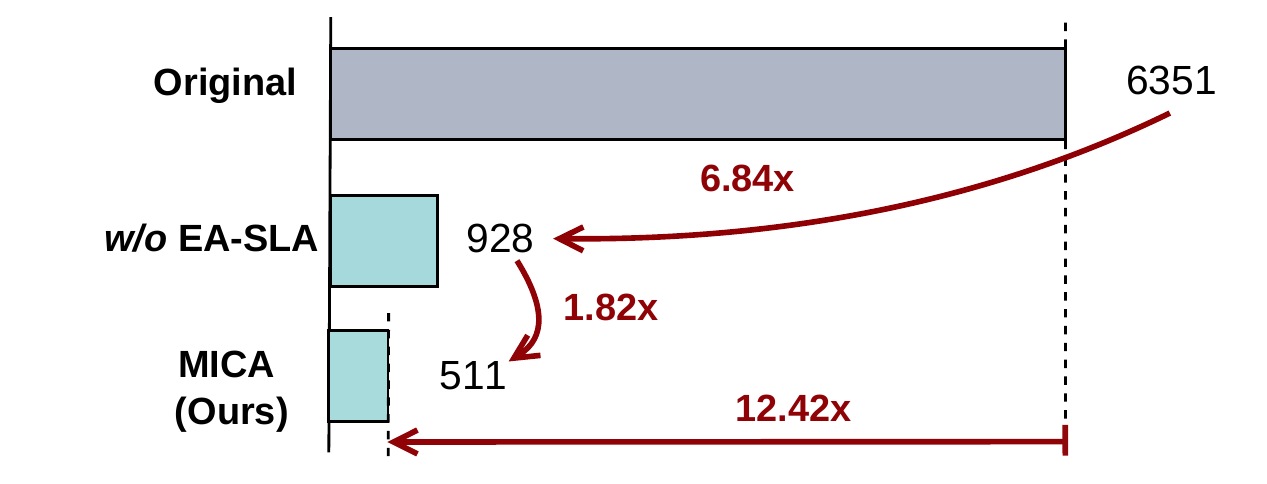}
    \caption{\textbf{Inference Speedup of Ablation Variants (Wan2.1 14B, 720p).}}
    \label{fig:ablation_efficiency}
\end{figure}

To isolate the contribution of each proposed module, we conduct a subtractive ablation study on the Wan2.1-14B model. We visualize the inference efficiency of key variants in Figure~\ref{fig:ablation_efficiency} and report the corresponding generation fidelity in Table~\ref{tab:ablation_quality}.

\begin{table}[!t]
\centering
\caption{\textbf{Ablation Study on Generation Quality.}}
\label{tab:ablation_quality}
\resizebox{\columnwidth}{!}{
\begin{tabular}{lccccc}
\toprule
\textbf{Method} & \textbf{Total} $\uparrow$ & \textbf{AQ} $\uparrow$ & \textbf{SE} $\uparrow$ & \textbf{MO} $\uparrow$ & \textbf{SC} $\uparrow$ \\
\midrule
\multicolumn{6}{c}{\textit{— Wan2.1 14B (480p) —}} \\
\midrule
\textbf{\method (Ours)} & \underline{80.59} & \underline{61.40} & \textbf{61.83} & \textbf{59.37} & \textbf{92.61}\\
\hspace{2pt}\textit{w/o} CAS           & 78.03 & 56.95 & 52.19 & 35.98 & 90.77\\
\hspace{2pt}\textit{w/o} Entropy       & \textbf{80.73} & 61.24 & 59.37 & \underline{58.67} & 91.00 \\
\hspace{2pt}\textit{w/o} EA-SLA        & 80.38 & \textbf{61.46} & \underline{60.99} & 57.23 & \underline{92.56} \\
\hspace{2pt}\textit{w/o} Both          & 75.88 & 52.47 & 42.06 & 31.95 & 90.61 \\
\midrule
\multicolumn{6}{c}{\textit{— Wan2.1 14B (720p) —}} \\
\midrule
\textbf{\method (Ours)} & \textbf{82.22} & \underline{62.87} & \textbf{63.65} & \textbf{72.27} & \textbf{92.40} \\
\hspace{2pt}\textit{w/o} CAS            & 79.52 & 57.93 & 55.39 & 50.91 & 91.34 \\
\hspace{2pt}\textit{w/o} Entropy        & \underline{82.18} & \textbf{63.13} & \underline{62.30} & 69.27 & \underline{92.15} \\
\hspace{2pt}\textit{w/o} EA-SLA         & 81.72 & 62.63 & 61.04 & \underline{70.30} & 91.56 \\
\hspace{2pt}\textit{w/o} Both           & 77.12 & 52.87 & 51.19 & 37.07 & 90.23 \\
\bottomrule
\end{tabular}
}
\end{table}

Starting from our complete framework, we sequentially disable key components to define five ablation configurations:
(1) \textbf{\method (Ours)}: the full framework integrating CAS and EA-SLA;
(2) \textbf{\textit{w/o} CAS}: reverts our dynamic temporal scheduling to a static shift schedule;
(3) \textbf{\textit{w/o} Entropy}: disables entropy-aware layer routing in favor of Uniform SLA across all layers;
(4) \textbf{\textit{w/o} EA-SLA}: removes spatial sparsification entirely, falling back to dense Full Attention;
(5) \textbf{\textit{w/o} Both}: discards both proposed optimizations, degrading to the reproduced Pyramidal Flow$^*$ baseline.

\begin{figure*}[!t]
    \centering
    \includegraphics[width=0.90\textwidth]{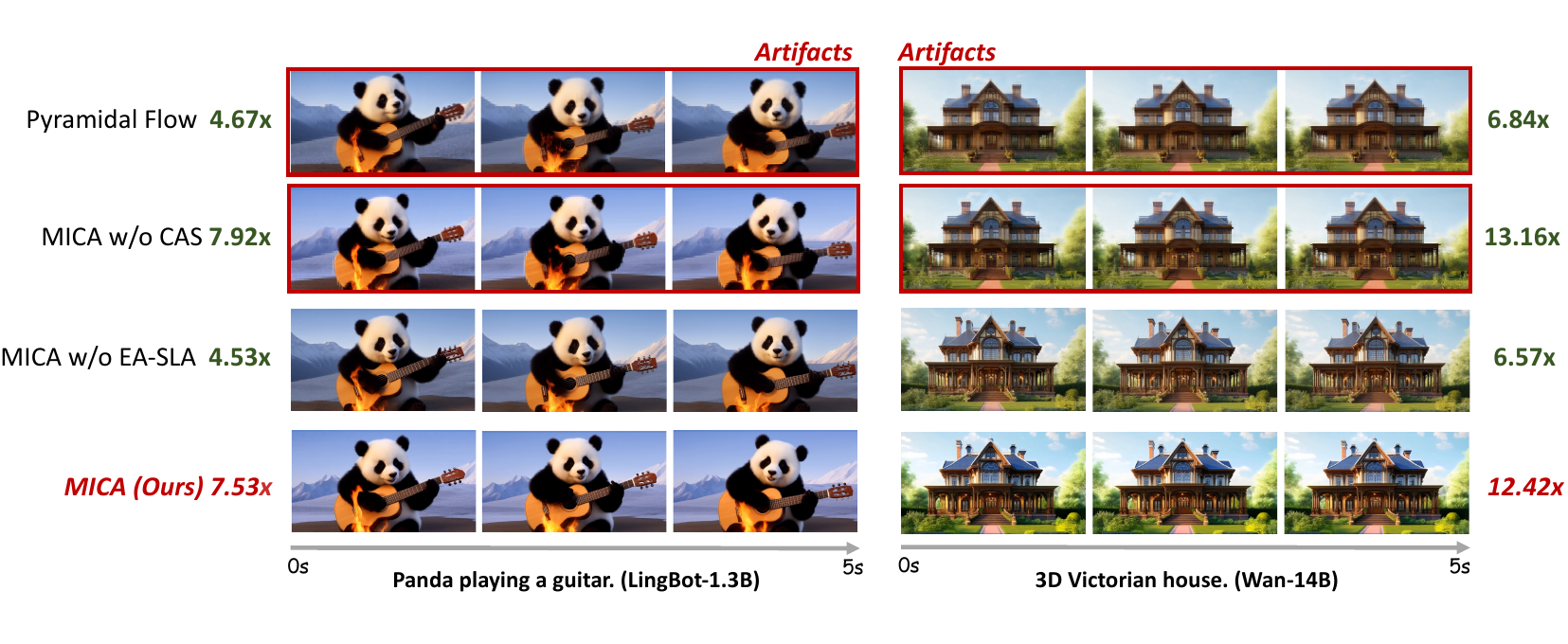}
    \caption{\textbf{Qualitative comparison.} \method reduces visible structural artifacts in the presented examples while substantially lowering inference latency. Full prompts are provided in ~\ref{sec:prompts}.}
    \label{fig:visualization}
\end{figure*}

To diagnose the behavior of each component beyond the aggregate Total Score, we report four VBench sub-metrics following~\cite{yang2025cogvideoxtexttovideodiffusionmodels,zhang2025sla}: Aesthetic Quality (AQ), Subject Consistency (SC), Scene (SE), and Multiple Objects (MO), as holistic metrics such as Color can assign high scores even to static or structurally degraded videos. As shown in Table~\ref{tab:ablation_quality}, disabling curvature-adaptive scheduling (\textbf{\textit{w/o} CAS}) causes substantial degradation across both resolutions (e.g., Total Score drops from 82.22 to 79.52 and MO drops from 72.27 to 50.91 at 720p). Notably, CAS analytically derives large global shift values (30 to 60) that far exceed standard static defaults, concentrating low-resolution steps in the high-curvature regime to limit early error accumulation.

Comparing entropy-aware routing against uniform spatial sparsification (\textbf{\textit{w/o} Entropy}) highlights the benefit of selective layer-wise full-attention retention. Although \textbf{\textit{w/o} Entropy} shows a slight edge in 480p Total Score ($+0.14$) and 720p AQ ($+0.26$), \method consistently outperforms it on structural and compositional metrics (SE, MO, and SC) across both resolutions. This advantage is especially pronounced at 720p, where \method improves MO by $+3.00$ points (72.27 vs.\ 69.27) and SE by $+1.35$ points (63.65 vs.\ 62.30).

Finally, compared to the multi-resolution dense-attention variant (\textbf{\textit{w/o} EA-SLA}), \method achieves an additional $1.82\times$ speedup at 720p (Figure~\ref{fig:ablation_efficiency}) while attaining comparable or higher scores across the evaluated metrics (e.g., 82.22 vs.\ 81.72 Total Score and 72.27 vs.\ 70.30 MO at 720p). Because high-resolution stages primarily refine fine local textures, retaining dense attention in high-entropy layers while sparsifying lower-entropy layers can help curb attention dilution over redundant background tokens~\cite{DynamicViT,TokenMerging}, preserving fine-grained fidelity alongside substantial speedup.

\subsection{Qualitative Analysis}
\label{sec:qualitative}

To qualitatively complement the quantitative ablations, Figure~\ref{fig:visualization} compares generated frames on both LingBot-1.3B and Wan2.1-14B. Variants lacking dynamic curvature scheduling (\textbf{\textit{w/o} Both} and \textbf{\textit{w/o} CAS}) exhibit noticeable structural distortions and artifacts. Comparing spatial operators, the multi-resolution dense-attention variant (\textbf{\textit{w/o} EA-SLA}) occasionally produces flatter lighting and softer geometric boundaries in fine architectural scenes, whereas \method preserves sharper rooflines, pillars, and local contrast while running nearly twice as fast.

\subsection{Scalability Analysis}
\label{sec:scalability}

\begin{figure}[!t]
\centering
\includegraphics[width=0.90\columnwidth]{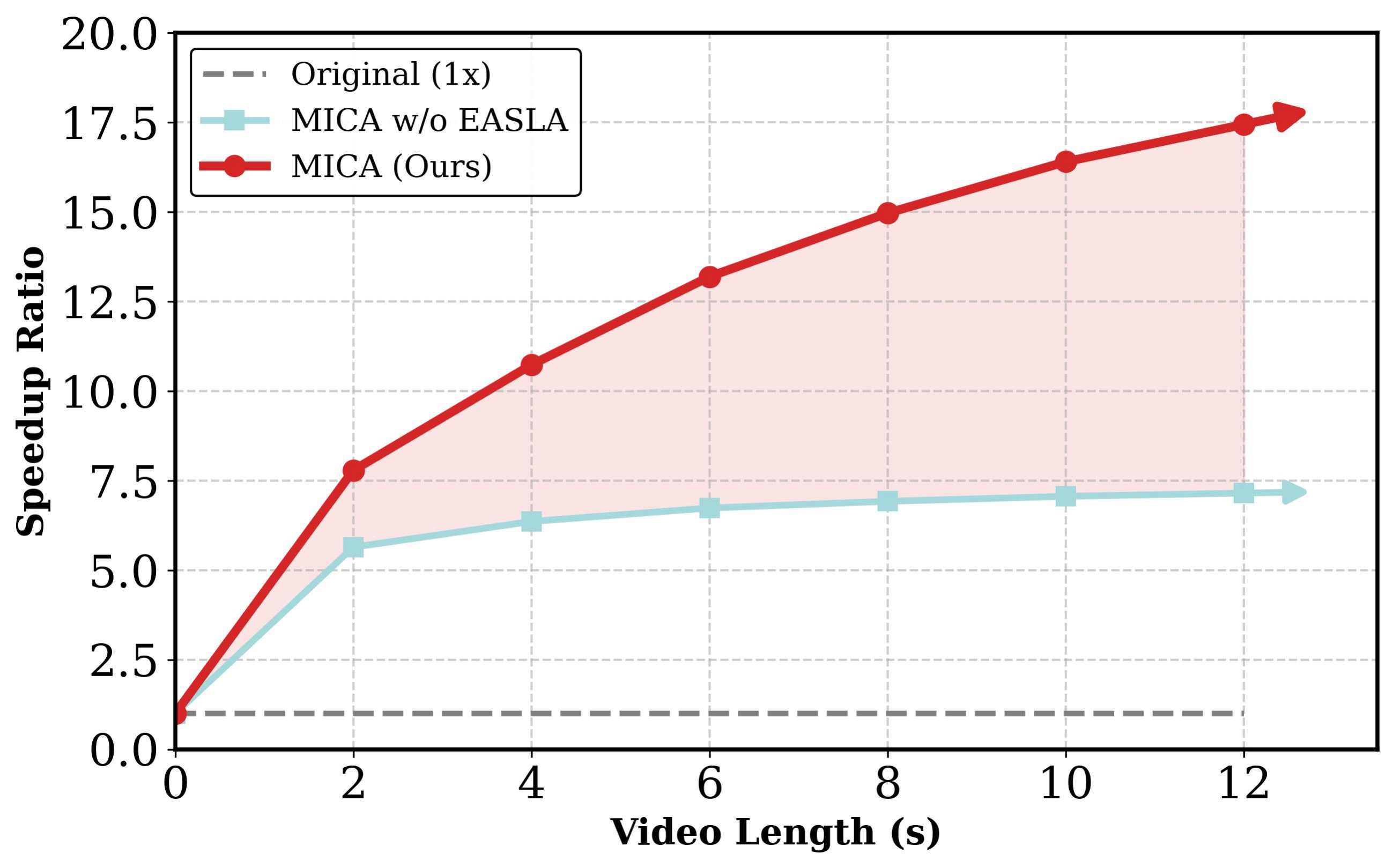}
\caption{\textbf{Speedup Scalability w.r.t.\ Video Length.}}
\label{fig:scaling}
\end{figure}

We further evaluate inference scalability across varying video lengths up to 12 seconds (Figure~\ref{fig:scaling}). Supported by multi-resolution processing, \textbf{\textit{w/o} EA-SLA} (light blue curve) provides a solid baseline speedup by reducing the number of expensive full-resolution steps; however, as sequence length grows, the $\mathcal{O}(N^2)$ dense attention in the remaining high-resolution steps increasingly dominates total latency, causing the speedup curve to plateau around $7\times$.

In contrast, \method alleviates this spatial bottleneck through EA-SLA. As video length extends from 2 to 12 seconds, the end-to-end speedup continues to grow steadily (red curve, exceeding $17\times$ at 12 seconds), delivering expanding efficiency gains for longer video generation.

%% file: tex/6-Conclusion.tex
\section{Conclusion}
\label{sec:conclusion}

We presented \method, a training-free multi-resolution framework for accelerating video Diffusion Transformers. By combining Temporal-Noise Synchronization, Curvature-Adaptive Scheduling (CAS), and Entropy-Aware Sparse-Linear Attention (EA-SLA), \method aligns computation with spatiotemporal information density. On a single NVIDIA H20 GPU at 720p, it achieves speedups of up to $12.42\times$ on Wan2.1-14B and $7.53\times$ on LingBot-1.3B while staying within $1.79$ and $0.94$ VBench points of dense inference, respectively.

\textbf{Limitations.} Curvature-based scheduling and entropy-based routing serve as practical heuristics rather than globally optimal criteria, and multi-resolution inference depends on the base model's fidelity at lower resolutions. Broader model coverage and budget-matched routing comparisons remain directions for future work.

%% file: tex/Appendix.tex
\section{Detailed Prompts}
\label{sec:prompts}

In our experiments, we utilize the following detailed
text prompts to generate the corresponding videos:

\begin{description}
    \item[Panda playing a guitar:]
    ``A joyful, fluffy panda playing a guitar near a
    warm campfire, set against a backdrop of snow-capped
    mountains. Close-up view with gentle camera pans.''

    \item[3D Victorian house:]
    ``A detailed 3D model of a grand Victorian house
    from the 1800s, showcasing intricate wooden details,
    tall windows, and a steep roof. The exterior is
    painted in warm pastel colors with lush green
    gardens surrounding it. Wide shot.''

    \item[A white rabbit in a forest:]
    ``High-quality macro cinematography,
    hyper-photorealistic, 8k resolution.
    A pristine, fluffy white rabbit with pink eyes is
    wearing a glossy, vibrant purple silk cape.
    It hops gracefully forward across a lush, bright
    green mossy forest floor, surrounded by detailed
    pastel-pink spotted mushrooms and green ferns.
    Medium tracking shot following the rabbit.
    As it moves, the smooth silk cape billows and
    ripples dynamically in the wind, catching the light.
    Incredibly detailed fur textures and sharp fabric
    reflections. Soft, bright diffused natural lighting,
    shallow depth of field with a beautiful bokeh
    background.''
\end{description}